\documentclass{article}

\usepackage[eandd, final]{neurips_2026}

\usepackage[utf8]{inputenc} 
\usepackage[T1]{fontenc}    
\usepackage{hyperref}       
\usepackage{url}            
\usepackage{booktabs}       
\usepackage{amsfonts}       
\usepackage{nicefrac}       
\usepackage{microtype}      
\usepackage{xcolor}         

\usepackage{microtype}
\usepackage{graphicx}
\usepackage{subcaption}
\usepackage{booktabs} 

\usepackage{CJKutf8}

\usepackage{url}
\usepackage[verbatim]{minted}  
\usepackage{booktabs}       
\usepackage{amsfonts}       
\usepackage{nicefrac}       
\usepackage{microtype}      
\usepackage[dvipsnames]{xcolor}    
\usepackage{xcolor}         
\usepackage{paralist}
\usepackage{amsmath}
\usepackage{multirow,makecell}
\usepackage{color, colortbl}
\usepackage{wrapfig}
\usepackage{tocloft}   
\usepackage{printlen}

\usepackage{tikz}
\usetikzlibrary{positioning,arrows.meta, shapes, shapes.geometric, shapes.symbols, fit, backgrounds, calc, decorations.pathreplacing}

\definecolor{deepgrey}{HTML}{4A4A4A}
\definecolor{softgrey}{HTML}{F0F0F0}
\definecolor{softgrey2}{HTML}{FAFAFA}
\definecolor{deepgreen}{HTML}{3B7E3B}
\definecolor{softgreen}{HTML}{E4F3E4}
\definecolor{deepblue}{HTML}{143A66}
\definecolor{softblue}{HTML}{E9F2FB}
\definecolor{deeporange}{HTML}{D86832}
\definecolor{softorange}{HTML}{FCE8DA}

\usepackage{hyperref}

  \hypersetup{
    colorlinks=true,
    linkcolor=Blue,
    urlcolor=Blue,
    citecolor=Blue
  }

\makeatletter
\let\H@addcontentsline\addcontentsline 
\def\addcontentsline#1#2#3{}          
\makeatother

\usepackage{amsmath}
\usepackage{amssymb}
\usepackage{mathtools}
\usepackage{amsthm}

\usepackage[capitalize,noabbrev]{cleveref}

\usepackage{siunitx}
\title{Hidden Positives: Why Code Retrieval Benchmarks Underestimate Model Quality}

\author{%
  Maria Ivanova \thanks{Correspondence to: Maria Ivanova <ivanova.m.pe@gmail.com>}   \\
  YSDA, Applied AI Institute\\
  \And
  Vitaly Kadulin \\
  GigaCode Research Center \\
  \And
  Dmitrii Babaev \\
  GigaCode Research Center \\
}

\begin{document}

\maketitle

\begin{abstract}
Text-code embeddings underpin modern code intelligence systems, but progress in this area is held back by a systemic problem: code retrieval benchmarks routinely treat valid alternative implementations as negatives, making cross-model comparison unstable and depressing measured performance. In a six-benchmark audit of 11{,}861 sampled query-code pairs, between 58.9\% and 92.6\% of candidates marked as relevant by GPT-5.4 are absent from the original positive labels. To address this evaluation inconsistency, we adopt a unified protocol in which a single LLM judge re-annotates the top-10 retrieved candidates for every model under a fixed prompt, replacing heterogeneous annotation protocols with a consistent semantic standard. Applying a related idea at training time, we use a smaller LLM-supervised reranker to construct MegaCode, the largest semantically curated dataset for code search to date, with 193M positive (text, code) pairs, roughly an order of magnitude larger than prior curated corpora, and train a family of embedding models on it at four scales (0.5B-7B) with contrastive learning. Under the unified LLM-judged protocol, our fine-tuned 0.5B model achieves a higher average MRR@10 than the evaluated prior open code-retrieval embeddings with up to 8B parameters, while the fine-tuned 7B model outperforms the strongest baseline by 4.6 points.

\end{abstract}

\section{Introduction}
 
Aligning natural language with source code is a central problem in machine learning for software engineering. High-quality text-code embeddings~\citep{zhang2024code, gunther2025jina, infly-ai_2025, sureshcornstack} support semantic code search, repository navigation, code question answering, and retrieval-augmented generation by enabling fast similarity-based retrieval in a shared vector space. Over the past several years, progress has been driven by pretrained dual-encoder architectures and contrastive objectives, from early models such as CodeBERT~\citep{feng-etal-2020-codebert}, GraphCodeBERT~\citep{guo2021graphcodebert}, and UniXCoder~\citep{guo-etal-2022-unixcoder} to recent large-scale embedding models that underpin modern code retrieval-augmented generation systems, including CodeSAGE~\citep{zhang2024code}, Jina Embeddings~\citep{gunther2025jina}, and Qwen3-Embedding~\citep{zhang2025qwen3}. Nevertheless, performance improvements from scaling models and training data have become increasingly incremental, suggesting that key bottlenecks lie outside model capacity alone. We argue that two issues dominate in practice: semantic noise in large-scale training pairs and inconsistent evaluation protocols. 

First, evaluation for code retrieval remains fragmented, and benchmark annotations are systematically incomplete: many retrieved snippets that satisfy a query are unlabeled positives. We expand on this evaluation problem with concrete examples in Section~\ref{sec_motiv}. Second, most existing models construct pre-training corpora using heuristic alignment rules, typically by extracting function docstrings as text~\citep{zhang2024code, sureshcornstack, jina-embeddings-v2-base-code} and filtering out code that cannot be parsed into an abstract syntax tree to ensure syntactic correctness~\citep{sureshcornstack, guo2021graphcodebert}. While scalable, these procedures admit substantial noise: docstrings may be outdated, overly generic, or describe different functionality. In our analysis, a large fraction of heuristic (comment, function) candidates fail basic semantic relevance. To the best of our knowledge, no prior work explicitly curates large-scale contrastive code-retrieval data using semantic filtering, underscoring the need to move beyond heuristic pairing.


To address these challenges, we introduce \textbf{MegaCode}, a framework for training a family of high-performing text-code embedding models with an emphasis on semantic alignment and a unified evaluation protocol based on an LLM-as-a-judge approach that re-annotates all benchmarks with an instruction-tuned model.

\textbf{Our main contributions are}:
\begin{enumerate}

    \item We introduce a unified LLM-judged protocol for consistent evaluation across code retrieval benchmarks.


    \item We construct the largest semantically curated text-code dataset to date, consisting of 192.9M positive pairs for pre-training and a focused fine-tuning set of 680k queries, each with at least one positive and at least one
challenging hard negative.
    
    \item We present a family of high-performing embedding models across four scales (0.5B to 7B parameters). The dataset corpus and model checkpoints are publicly available at \url{https://huggingface.co/collections/GigaCode/megacode}. 
    

\item We evaluate six code-search benchmarks and show that under our training recipe and evaluation protocols, semantic
filtering and hard-negative construction contribute gains comparable to or larger than parameter scaling from 0.5B to 7B. The training and
evaluation code is publicly available at
\url{https://github.com/GigaCode-AI/MegaCode-Embeddings}.
    
\end{enumerate}

\section{Motivation: Missing Positives in Code Retrieval Benchmarks}\label{sec_motiv}


The standard data construction recipe in code retrieval pairs each natural language query with a single ground-truth snippet. This produces benchmarks whose relevance annotations can be systematically incomplete: candidate pools often contain multiple implementations that satisfy the same query, but only one is annotated as positive and the others are treated as irrelevant. Such hidden positives penalize models that retrieve valid alternatives and depress measured performance, since a model that retrieves a different correct implementation receives no credit for it.

\begin{table}[H]
\centering
\small
\setlength{\tabcolsep}{5pt}
\renewcommand{\arraystretch}{1.12}
\caption{
Original benchmark labels versus GPT-5.4 judgments
on \num{11861} pairs.
The shaded column shows candidate hidden positives. The final column reports their share among
GPT-positive pairs.
}
\label{tab:confusion_mat_rule_llm}

\begin{tabular}{lrrrrr@{\hspace{1.5em}}r}
\toprule
& &
\multicolumn{2}{c}{Original label: 0}
&
\multicolumn{2}{c}{Original label: 1}
& \textbf{Hidden positives}  \\
\cmidrule(lr){3-4}
\cmidrule(lr){5-6}
\textbf{Benchmark}
& \textbf{Pairs}
& GPT: 0
& \cellcolor{blue!8}\textbf{GPT: 1}
& GPT: 0
& GPT: 1
& \textbf{among GPT:1 (\%)} \\
\midrule
CoSQA
& \num{1954} & \num{1536}
& \cellcolor{blue!8}\num{374}
& 14 & 30 & 92.6 \\

CoSQA+    & \num{2000}  & \num{1603} & \cellcolor{blue!8}\num{343}     & 8  & 46  & 88.2 \\

CSN-Adv
& \num{1989} & \num{1651}
& \cellcolor{blue!8}\num{306}
& 1 & 31 & 90.8 \\

CSN-Orig
& \num{1999} & \num{1859}
& \cellcolor{blue!8}\num{108}
& 2 & 30 & 78.3 \\

CSN-Query
& \num{1977} & \num{1677}
& \cellcolor{blue!8}\num{152}
& 42 & 106 & 58.9 \\

RepoQA
& \num{1942} & \num{1644}
& \cellcolor{blue!8}\num{260}
& 0 & 38 & 87.2 \\
\midrule
\textbf{All}
& \textbf{\num{11861}} & \num{9970}
& \cellcolor{blue!8}\textbf{\num{1543}}
& 67 & 281 & \textbf{84.6} \\
\bottomrule
\end{tabular}
\end{table}




To quantify the prevalence of hidden positives, we release and analyze a random sample of 11{,}861 query-code pairs from six benchmarks. The sample contains approximately 2{,000 pairs per benchmark and includes the original labels together with binary judgments from Qwen3-32B and GPT-5.4. For CSN-Query, we binarize the original 0-3 human judgments at the query-code pair level: label 1 requires all available annotations to be non-zero, while pairs with any zero annotation or no human annotation receive label 0.

Table~\ref{tab:confusion_mat_rule_llm} compares the original benchmark labels with GPT-5.4 judgments. GPT-5.4 marks 1{,}824 candidates as relevant, of which 1{,}543 (84.6\%) have an original negative label. The corresponding proportion ranges from 58.9\% on CSN-Query to 92.6\% on CoSQA. These results indicate that a large fraction of candidates satisfying the judge's relevance criterion are treated as negative by the original annotations. An analogous original-label comparison for Qwen3-32B is reported in Table~\ref{tab:confusion_original_qwen}. Qwen3-32B and GPT-5.4 agree on 90.4\% of all 11{,}861 pairs, with Cohen's $\kappa=0.67$.

\begin{table}[H]
\centering
\small
\setlength{\tabcolsep}{4pt}
\renewcommand{\arraystretch}{1.12}
\caption{
Candidate hidden positives identified by GPT-5.4 and Qwen3-32B. Share is the percentage of pairs with original label 0 among all pairs assigned label 1 by that judge.
}
\label{tab:hidden_positives_by_judge}
\begin{tabular}{@{}lrrr@{\hspace{1.5em}}rrr@{}}
\toprule
& \multicolumn{3}{c}{GPT-5.4}
& \multicolumn{3}{c}{Qwen3-32B} \\
\cmidrule(lr){2-4}
\cmidrule(lr){5-7}
Benchmark
& \shortstack{Original 0\\and judge 1}
& \shortstack{All\\judge 1}
& Share (\%)
& \shortstack{Original 0\\and judge 1}
& \shortstack{All\\judge 1}
& Share (\%) \\
\midrule
CoSQA
& \num{374} & \num{404} & 92.6
& \num{422} & \num{451} & 93.6 \\

CoSQA+    & \num{343}     & \num{389}     & 88.2 & \num{349}     & \num{400}     & 87.2 \\

CSN-Adv
& \num{306} & \num{337} & 90.8
& \num{545} & \num{573} & 95.1 \\

CSN-Orig
& \num{108} & \num{138} & 78.3
& \num{237} & \num{268} & 88.4 \\

CSN-Query
& \num{152} & \num{258} & 58.9
& \num{166} & \num{271} & 61.3 \\

RepoQA
& \num{260} & \num{298} & 87.2
& \num{432} & \num{467} & 92.5 \\
\midrule
\textbf{All}
& \textbf{\num{1543}}
& \textbf{\num{1824}}
& \textbf{84.6}
& \textbf{\num{2151}}
& \textbf{\num{2430}}
& \textbf{88.5} \\
\bottomrule
\end{tabular}
\end{table}

Table~\ref{tab:hidden_positives_by_judge} compares the frequency of hidden positives among candidates that each judge marks as relevant. The pattern holds for both judges across the six benchmarks, with CSN-Query giving the lowest proportion in both cases. Under positive consensus between the two judges, 1{,}291 of 1{,}556 judged-relevant pairs (83.0\%) are absent from the original positive labels. Agreement between LLM judges measures consistency rather than correctness and therefore motivates direct human inspection. 


\begin{table}[H]
\centering
\small
\setlength{\tabcolsep}{4pt}
\renewcommand{\arraystretch}{1.12}
\caption{
Audit of all \num{1543} pairs with original label 0
and GPT-5.4 label 1.
Judge columns report relevance judgments, manual review reports pairs confirmed as relevant.
}
\label{tab:manual-hidden-positives}

\begin{tabular}{
  @{}lr
  @{\hspace{1.2em}}rr
  @{\hspace{1.2em}}rr
  @{\hspace{1.2em}}rr@{}
}
\toprule
\multirow{2}{*}{Benchmark}
& \multirow{2}{*}{Audited}
& \multicolumn{2}{c}{Qwen3-32B}
& \multicolumn{2}{c}{Claude-Opus-4.6}
& \multicolumn{2}{c}{Manual review} \\
\cmidrule(lr){3-4}
\cmidrule(lr){5-6}
\cmidrule(lr){7-8}
& & Relevant & (\%)
  & Relevant & (\%)
  & Confirmed & (\%) \\
\midrule
CoSQA
& \num{374}
& \num{305} & 81.6
& \num{357} & 95.5
& \num{360} & 96.3 \\

CoSQA+    
& \num{343}     
& \num{267}     & 77.8 
& \num{249}     & 72.6  
& \num{259}     & 75.5  \\

CSN-Adv
& \num{306}
& \num{263} & 85.9
& \num{301} & 98.4
& \num{301} & 98.4 \\

CSN-Orig
& \num{108}
& \num{92} & 85.2
& \num{106} & 98.1
& \num{107} & 99.1 \\

CSN-Query
& \num{152}
& \num{131} & 86.2
& \num{152} & 100.0
& \num{152} & 100.0 \\

RepoQA
& \num{260}
& \num{233} & 89.6
& \num{259} & 99.6
& \num{258} & 99.2 \\
\midrule

\textbf{All}
& \textbf{\num{1543}}
& \textbf{\num{1291}} & \textbf{83.7}
& \textbf{\num{1424}} & \textbf{92.3}
& \textbf{\num{1437}} & \textbf{93.1} \\
\bottomrule
\end{tabular}
\end{table}

We manually reviewed the complete disagreement category in which the original label is negative and GPT-5.4 predicts relevance. This category contains exactly 1{,}543 pairs in the released sample. Table~\ref{tab:manual-hidden-positives} reports the results by benchmark, and the released artifacts include every reviewed pair, the model judgments, and the manual verdict. We confirmed 1{,}437 of these pairs (93.1\%) as relevant. Claude-Opus-4.6 marks 1{,}424 of the 1{,}543 pairs as relevant (92.3\%). Manual confirmation is 95.6\% for the 1{,}291 pairs jointly accepted by Qwen3-32B and GPT-5.4: 1{,}234 of these pairs are confirmed as relevant.
These results provide direct evidence for hidden positives within the audited category and show that positive consensus identifies a particularly reliable subset. They do not estimate judge accuracy over the full evaluation distribution or independently validate the resulting model rankings.

To illustrate the same failure mode qualitatively, Table~\ref{tab:false_negative_examples} shows cases from our manual inspection. Each example has an original negative label, although the code provides a plausible alternative implementation of the query. The examples span all retrieval benchmarks. They show how original annotations can fail to cover multiple valid implementations. 
\begin{table}[hbt]
\centering
\scriptsize
\caption{Unlabeled positives examples (false negative) across benchmarks.}
\label{tab:false_negative_examples}
\begin{tabular}{l|c|c}
\hline
\rowcolor{gray!30}
\textbf{Bench} &\textbf{Labeled positive} & \textbf{Unlabeled positive} \\
\midrule
\rowcolor{gray!10}
\multicolumn{3}{l}{Query: \texttt{python how to create date from string}} \\
\midrule
CoSQA &
\begin{minipage}{0.4\textwidth}\tiny
\begin{minted}[breaklines]{python}
def get_from_gnucash26_date(date_str: str) -> date:
    """ Creates a datetime from GnuCash 2.6 date string """
    date_format = "%Y%m%d"
    result = datetime.strptime(date_str, date_format).date()
    return result
\end{minted}
\end{minipage}
&
\begin{minipage}{0.4\textwidth}\tiny
\begin{minted}[breaklines]{python}
def parse(self, s):
    """         Parses a date string formatted like ``YYYY-MM-DD``.         """
    return datetime.datetime.strptime(s, self.date_format).date()
\end{minted}
\end{minipage} \\ 
\midrule
\rowcolor{gray!10}
\multicolumn{3}{l}{Query: \texttt{deleting an element from a dictionary python}} \\
\midrule
CoSQA+
&
\begin{minipage}{0.4\textwidth}\tiny
\begin{minted}[breaklines]{python}
def dict_minus(d, *keys):
    """Delete key(s) from dict if exists, returning resulting dict"""
    d = dict(d)
    for key in keys:
        try: del d[key]
        except: pass
    return d
\end{minted}
\end{minipage}
&
\begin{minipage}{0.4\textwidth}\tiny
\begin{minted}[breaklines]{python}
def getAndRemoveKey(cls, dictionary, key):
    val = None
    if key in dictionary:
        val = dictionary[key]
        del dictionary[key]
    return val
\end{minted}
\end{minipage} \\
\midrule
\rowcolor{gray!10}
\multicolumn{3}{l}{Query: \texttt{format date}} \\
\midrule

CSN-Query
&
\begin{minipage}{0.4\textwidth}
\tiny
\begin{minted}[breaklines]{java}
public static String format(Date date, String format) {
    Parameters.checkNotNull(date);
    return new SimpleDateFormat(format)
    .format(date);
}
\end{minted}
\end{minipage}
&
\begin{minipage}{0.4\textwidth}
\tiny
\begin{minted}[breaklines]{java}
public static String dateToStr(Date dateDate) {
    String dateString = FORMATTER_SHORT
    .format(dateDate);
    return dateString;
}
\end{minted}
\end{minipage} \\ 
\midrule
\rowcolor{gray!10}
\multicolumn{3}{l}{Query: \texttt{The function is designed to randomly select a subset of existing edges from a graph,} }\\ 
\rowcolor{gray!10}
\multicolumn{3}{l}{\texttt{which can be used to train models that require a sample of positive interactions.}}\\
\midrule
RepoQA
&
\begin{minipage}{0.4\textwidth}
\tiny
\begin{minted}[breaklines]{python}
def positive_sampling(self, edge_index: Tensor) -> Tensor:
    pos_edge_index, _ = dropout_edge(edge_index, p=1. - self.edge_sample_ratio, training=self.training)
    return pos_edge_index
\end{minted}
\end{minipage}
&
\begin{minipage}{0.4\textwidth}
\tiny
\begin{minted}[breaklines]{python}
def sample_from_edges(self, inputs, neg_sampling):
    out = edge_sample(inputs, neg_sampling)
    if self.subgraph_type == SubgraphType.bidirectional:
        out = out.to_bidirectional()
    return out
\end{minted}
\end{minipage} \\ 
\midrule
\rowcolor{gray!10}
\multicolumn{3}{l}{Query: \texttt{Convert data to json string representation .} }\\ 
\midrule

CSN-Adv
&
\begin{minipage}{0.4\textwidth}
\tiny
\begin{minted}[breaklines]{python}
def Func(arg_0): arg_1 = dict(vars(arg_0), sort_keys = True) arg_1['type'] = arg_0.__class__.__name__ return json.dumps(arg_1)
\end{minted}
\end{minipage}
&
\begin{minipage}{0.4\textwidth}
\tiny
\begin{minted}[breaklines]{python}
def Func(arg_0, arg_1 = False ): if arg_1: return json. dumps(arg_0, sort_keys = True, arg_1 = 2, separators = ( ',' , ': ')) else: return json.dumps(arg_0, sort_keys = True)
\end{minted}
\end{minipage} \\ 
\midrule
\rowcolor{gray!10}
\multicolumn{3}{l}{Query: \texttt{Call to get a resource.} }\\ 
\midrule
CSN-Orig &
\begin{minipage}{0.4\textwidth}
\tiny
\begin{minted}[breaklines]{python}
def _call(self, resource, params): 
    url = self.URL 
    if self.api_token: 
        r = self.fetch(url, payload = params, verify = False) 
        return r.text
\end{minted}
\end{minipage}
&
\begin{minipage}{0.4\textwidth}
\tiny
\begin{minted}[breaklines]{python}
def get(self, url, params, **kwargs): 
    kwargs [ 'params' ] = params 
    return self.request('GET' , url, **kwargs)
\end{minted}
\end{minipage} \\ 
\bottomrule
\end{tabular}
\end{table}

The comparison also reveals disagreements in the opposite direction. Overall, GPT-5.4 retains the positive label for 281 of the 348 original positive pairs (80.7\%) and assigns a negative label to the remaining 67. These decisions should not automatically be interpreted as errors in either annotation source: natural-language queries can be ambiguous, and original benchmark protocols differ in how they treat partially useful code. Nevertheless, the disagreement shows that the original labels and LLM judgments encode non-identical relevance criteria.

Table~\ref{tab:false_positive_examples} illustrates this reverse direction of disagreement using originally positive pairs that GPT-5.4 judges irrelevant. For example, in CoSQA the q20353 query \textit{``how to make letters uppercase in python skipping spaces''} is paired with the d20353 function, which returns only the uppercase characters already present in the input instead of converting the input to uppercase.  This example makes the disagreement concrete without implying that every such disagreement is necessarily an error in the original annotations.
\begin{table}[t]
\centering
\scriptsize
\caption{False positive examples across benchmarks. }
\label{tab:false_positive_examples}
\begin{tabular}{l|l|c}
\hline
\rowcolor{gray!30}
\textbf{Bench} & \textbf{Query} & \textbf{False Positive} \\
\hline
CoSQA &
\begin{minipage}{0.25\textwidth}\tiny
\begin{minted}[breaklines]{text}
how to make letters uppercase in python skipping spaces
\end{minted}
\end{minipage}
&
\begin{minipage}{0.55\textwidth}\tiny
\vspace{0.15em} 

\begin{minted}[breaklines]{python}
def uppercase_chars(string: any) -> str:
    """Return all (and only) the uppercase chars in the given string."""
    return ''.join([c if c.isupper() else '' for c in str(string)])
\end{minted}
\end{minipage}
\\ \hline
CoSQA+
&
\begin{minipage}{0.25\textwidth}\tiny
\begin{minted}[breaklines]{text}
read in csv as numpy array python
\end{minted}
\end{minipage}
&
\begin{minipage}{0.55\textwidth}\tiny
\vspace{0.15em} 
\begin{minted}[breaklines]{python}
def fetch_csv_dataframe(download_url, filename=None, subdir=None, **pandas_kwargs):
    path = fetch_file(download_url=download_url, filename=filename, decompress=True, subdir=subdir)
    return pd.read_csv(path, **pandas_kwargs)
\end{minted}
\end{minipage}
\\ \hline

CSN-Query

&
\begin{minipage}{0.25\textwidth}\tiny
\begin{minted}[breaklines]{text}
convert json to csv
\end{minted}
\end{minipage}
&
\begin{minipage}{0.55\textwidth}\tiny
\vspace{0.15em} 
\begin{minted}[breaklines]{ruby}
def convert_to_json(data)
    json_array = data.map do |row|
        Locabulary::Item.build(row).to_h
    end
    @json_data = JSON.pretty_generate("predicate_name" => predicate_name, "values" => json_array)
end
\end{minted}
\end{minipage}
\\ \hline


RepoQA

&
\begin{minipage}{0.25\textwidth}\tiny
\begin{minted}[breaklines]{text}
To convert a 128-bit integer into a format suitable for storage or transmission.
\end{minted}
\end{minipage}
&
\begin{minipage}{0.55\textwidth}\tiny
\vspace{0.15em} 
\begin{minted}[breaklines]{rust}
fn serialize_i128(self, v: i128) -> Result<Self::Ok, Self::Error> {
        let _ = v;
        Err(Error::custom("i128 is not supported"))}
\end{minted}
\end{minipage}
\\ \hline


CSN-Orig

&
\begin{minipage}{0.25\textwidth}\tiny
\begin{minted}[breaklines]{text}
r \ =
\end{minted}
\end{minipage}
&

\begin{minipage}{0.55\textwidth}\tiny
\vspace{0.15em} 
\begin{minted}[breaklines]{python}
def t_EQUAL ( self , t ) : t . endlexpos = t . lexpos + len ( t . value ) return t
\end{minted}
\end{minipage}
\\ \hline

\end{tabular}
\end{table}


\paragraph{Toward a Unified Evaluation Protocol}
Beyond annotation incompleteness, code-retrieval benchmarks adopt fundamentally different relevance definitions, which makes cross-benchmark comparison unstable. \textbf{CSN-Orig} (CodeSearchNet)~\citep{husain2019codesearchnet}, its adversarial variant \textbf{CSN-Adv}~\citep{lu2021codexglue}, and \textbf{CoSQA}~\citep{huang2021cosqa} adopt a strict one-to-one assumption: each query is paired with a single ground-truth snippet and all others are treated as irrelevant. \textbf{CoSQA+}~\citep{gong2024cosqa+} follows a different strategy. Candidate pools are generated by retrieval and generation, and each (query, code) pair is labeled as relevant or not by DeepSeek-V3~\citep{deepseek2024deepseek}, with selective human review. While multiple positives are allowed, judgments are strictly binary, requiring full functional equivalence. \textbf{CSN-Query} (
also known as CSN99)~\citep{husain2019codesearchnet} introduces a graded protocol. For 99 real-world developer queries, the top-10 retrieved snippets are manually annotated on a 0-3 relevance scale, allowing partial credit. Each query has on average 4.5 relevant snippets, with some exceeding 20. However, annotator agreement remains moderate (Cohen’s kappa $\kappa \approx 0.47$), highlighting the intrinsic difficulty of semantic human judgment.  Identical (query, code) pairs can therefore receive contradictory labels across datasets: a partially useful snippet may receive a score of 1 or 2 in CSN-Query but be rejected in CoSQA+.

\textit{In the absence of a stable human ground truth for text-code relevance, we treat a single fixed LLM judge as an explicit modeling choice} that defines the evaluation task, enabling well-posed and reproducible comparative analysis.

\paragraph{A unified LLM-judged evaluation.}
The combination of incomplete labels in both directions and incompatible relevance definitions across benchmarks motivates the design choice we adopt for the rest of the paper: rather than relying on the original labels, we re-annotate the top-10 retrieved candidates for every model under a single fixed instruction and a single LLM judge \texttt{Claude-Opus-4.6}, applied uniformly across all  benchmarks. This replaces heterogeneous annotation protocols with a consistent semantic standard, recovers the unlabeled positives whose absence depresses measured performance, and removes the cross-dataset variation in what ``relevance'' means. 


\paragraph{Why not human relabeling?}
Exhaustive human relabeling is costly because code-search relevance is many-to-many: a single query can have many valid implementations spread across a large candidate pool. We therefore use a fixed LLM judge to define a consistent comparative protocol, not to claim a perfect replacement for human ground truth. Our audit quantifies missing labels in the sampled pairs: among candidates marked relevant by GPT-5.4, the fraction absent from the original positive labels ranges from 58.9\% to 92.6\% across the six audited benchmarks.

\input{schematic/schematic}

\section{The MegaCode Framework}


MegaCode pre-training dataset is constructed from the \texttt{smol-ids} subset~\citep{the-stack-v2-train-smol-ids} of the Stack v2~\citep{lozhkov2024starcoder}, a large-scale open-source corpus curated by the BigCode Project to support code language model pretraining. To ensure legal compliance, we retain only repositories with OSI-approved licenses (MIT and Apache-2.0), excluding fewer than 1\% of projects. From the remaining data, we select source files in 14 programming languages: C, C\#, C++, Go, Java, JS, TS, Kotlin, Lua, PHP, Python, R, Ruby, and Rust. 
We parse all filtered source files using Tree-sitter~\citep{tree-sitter} to obtain language-specific syntax trees and identify function boundaries and associated comments. To construct an initial pool of candidate (text, code) pairs, we merge consecutive single-line comments and contiguous docstring blocks into unified spans. We further remove structured annotations such as parameter lists and return tags to prevent trivial lexical cues from variable names and to avoid data leakage arising from overlap between the query and the executable code. Using the syntactic structure, we associate each comment with the nearest function definition based on positional proximity, under the heuristic assumption that adjacent comments describe the function. After pairing, we perform lexical deduplication by hashing comment and code text and removing identical pairs. This rule-based procedure yields an initial pool of approximately 300M candidate (comment, code) pairs, which we refine in subsequent stages using learned semantic filtering.

\paragraph{(A) Semantic Filtering via Reranking}\label{sec:reranker}

To improve the precision of heuristic (comment, function) pairs, we introduce a learned \emph{reranker} that performs semantic filtering. The reranker is trained to distinguish true comment-function alignment from semantically mismatched or irrelevant pairs, eliminating noise that would otherwise degrade downstream retrieval performance. Figure~\ref{fig:pipeline}(A) outlines the reranker training pipeline.

We start from an initial pool of 300M heuristic pairs and train a temporary embedder based on \texttt{qwen2.5-coder-0.5B} to serve as a weak retriever. We randomly sample 100k representative comments and construct a candidate pool of 1.1M functions (100k paired with the representative comments and an additional 1M randomly sampled). For each representative comment, we retrieve its top-20 nearest functions, yielding 2M (comment, function) pairs that are highly similar under the temporary embedder but may be either relevant or irrelevant. From these 2M pairs, we randomly sample a supervision set of 100k examples. We apply data augmentation by randomly removing function signatures with probability 0.5, following prior work (e.g., CodeSAGE~\citep{zhang2024code}), to reduce reliance on surface lexical cues. We then use a high-capacity LLM annotator to label each pair as relevant or irrelevant. Specifically, each pair is evaluated by an instruction-tuned \texttt{Qwen3-32B}~\citep{AnYang2025} model under a detailed prompt that asks whether the code addresses the comment query (Figure~\ref{fig:instruction}, Appendix~\ref{appendix:instruction}). 
This yields 100k labeled pairs with binary relevance labels. Using this labeled data, we fine-tune a cross-encoder reranker based on \texttt{qwen2.5-coder-1.5B}~\citep{hui2024qwen2} to approximate the LLM’s relevance judgments. Given a (comment, function) pair, the reranker outputs a scalar relevance score and is trained with a standard binary classification objective.

\paragraph{(B) Pre-training on filtered
positive pairs.}

We apply the reranker to filter the full 300M heuristic pairs, discarding all examples below a high-confidence threshold tuned for high precision. This yields a curated MegaCode corpus containing 192.9M positive pairs. A representative sample is provided in Appendix~\ref{appendix:data_sample}. Qualitative inspection suggests that a substantial fraction of retained (comment, snippet) pairs are \emph{easy positives} (representative examples are provided in Appendix~\ref{appendix:pairs_sample}). To reduce reliance on surface lexical cues, we apply data augmentation by randomly removing function signatures with probability 0.5, forcing the model to rely on the function body rather than the name alone. This encourages the learning of deeper code semantics and improves generalization in downstream retrieval tasks. We encode each comment and code sequence with a shared \texttt{qwen2.5-coder-0.5B}~\citep{hui2024qwen2} backbone and obtain a vector representation by taking the hidden state at the end-of-sequence (EOS) token. Let $q_i \in \mathbb{R}^d$ denote the embedding of the $i$-th comment (query) and $p_i \in \mathbb{R}^d$ the embedding of its corresponding code function (positive). We adopt a normalized dot-product similarity scaled by a fixed temperature parameter $\tau = 0.02$, following the CLIP formulation~\citep{radford2021learning}. The loss is computed symmetrically in both directions: each comment serves as a query over code candidates, and each code snippet serves as a query over comment candidates, encouraging one-to-one alignment within each batch. The training objective is

$\mathcal{L} = \frac{1}{2} \left[ \mathrm{CE}\left( \frac{Q P^\top}{\tau}, I \right) + \mathrm{CE}\left( \frac{P Q^\top}{\tau}, I \right)
\right]$, where $Q, P \in \mathbb{R}^{n \times d}$ are the matrices of comment and code embeddings in a batch of size $n$, $I$ is the identity matrix indicating one-to-one alignment, and $\mathrm{CE}$ denotes the cross-entropy loss. We optimize this objective on the filtered corpus to obtain the pretrained model, referred to as \texttt{MegaCode-emb-0.5b-pt}. Figure~\ref{fig:pipeline}(B) outlines the embedding model pretraining pipeline.

\paragraph{(C) Hard Negative Mining and Fine-Tuning.}\label{sec:hard_negative_ft}

To improve retrieval robustness, we perform hard-negative contrastive fine-tuning. Using the same reranker, described in paragraph (A) Semantic Filtering via Reranking, we first mine a challenging set of near-miss candidates. For each of 1M positive pairs randomly sampled from the augmented positive corpus, we retrieve the top-10 code candidates from a pool of 10M functions randomly sampled from the same corpus. We then re-score each candidate pair with the reranker: pairs with score $s > 1$ are labeled as positives, pairs with $s < -1$ as hard negatives, and neutral pairs ($-1 < s < 1$) are discarded. We retain only queries that admit at least one strong negative, resulting in a filtered set of approximately 680k text queries with both a positive and at least one hard negative, suitable for fine-tuning.

We fine-tune the pretrained encoder on this dataset using a triplet-style formulation. We obtain a vector representation of each comment, positive, and negative code sequence by taking the hidden state at the end-of-sequence (EOS) token. For each query the model is trained to assign the highest similarity to its ground-truth positive while suppressing similarity to negatives. We adopt a normalized dot-product similarity scaled by a fixed temperature parameter $\tau = 0.02$, following the CLIP formulation~\citep{radford2021learning}. For a batch of $n$ queries, we form a candidate pool of size $2n$ by concatenating the positive and negative code embeddings. Let $Q \in \mathbb{R}^{n \times d}$ denote the matrix of query embeddings, and let $C = [P; N] \in \mathbb{R}^{2n \times d}$ denote the concatenation of positive and negative code embeddings. We compute the similarity matrix 
$S = \frac{Q C^\top}{\tau} \in \mathbb{R}^{n \times 2n}$. The primary training signal is a cross-entropy loss that encourages each query to select its aligned positive among the $2n$ candidates: $\mathcal{L}_{\text{q}\rightarrow\text{c}} = \mathrm{CE}(S,\; I)$,
where $I = (1,\dots,n)$ indexes the positions of the positive code examples in the concatenated candidate pool. In addition, we include a reverse-direction term over the positive block to stabilize training:
$\mathcal{L}_{\text{c}\rightarrow\text{q}} = \mathrm{CE}(S_{[:,\,1:n]}^\top,\; I)$, where $S_{[:,\,1:n]}$ denotes the submatrix corresponding to positive code examples only. The final fine-tuning objective is the summed loss
$\mathcal{L}_{\text{ft}} = \mathcal{L}_{\text{q}\rightarrow\text{c}} + \mathcal{L}_{\text{c}\rightarrow\text{q}}$.
This fine-tuning stage sharpens retrieval performance on fine-grained distinctions among functionally similar code snippets. The resulting model is denoted \texttt{MegaCode-emb-0.5b-ft}. Figure~\ref{fig:pipeline}(C) outlines the embedding model fine-tuning pipeline.

\paragraph{Candidate-depth choices for data construction.}
We use top-20 retrieval for reranker supervision and top-10 retrieval for hard-negative mining because top-ranked candidates have the highest concentration of semantically related positives and difficult near-miss negatives. Candidates deeper in the ranking are increasingly dominated by easy negatives and therefore provide less useful training signal per reranker evaluation. These cutoffs are practical design choices rather than exhaustive positive coverage: relevant candidates below the respective cutoffs can be missed.

\begin{table*}[hbt]
\caption{Retrieval performance (MRR@10 ($\uparrow$), in \%) under the unified LLM-judged evaluation protocol with Claude-Opus-4.6. Best results within each size block are shown in \textbf{bold}.
}
\label{tab:main-results}
\centering
\small
\resizebox{\textwidth}{!}{%
\begin{tabular}{lccccccc|c}
\toprule
\rowcolor{gray!30}
Model & Params & CoSQA & CoSQA+ & CSN-Adv & CSN-Orig & CSN-Query & RepoQA & Avg \\
\midrule
\rowcolor{gray!10}
\multicolumn{9}{l}{\textit{Lexical baselines}} \\
TF-IDF (naive)      & & 40.9 & 46.2 & 31.7 & 51.3 & 54.1 & 39.2 & 43.9 \\
\rowcolor{gray!10}
TF-IDF (code-aware) & & 44.2 & 55.5 & 44.0 & 68.2 & 60.8 & 51.8 & 54.1 \\
BM25 (code-aware)   & & 45.5 & 56.5 & 44.9 & 69.5 & 64.2 & 51.5 & 55.4 \\
\addlinespace[2pt]
\midrule
\rowcolor{gray!10}
SFR-Embedding-Code-400M\_R      & \textit{0.4B} & 72.4 & 75.8 & 67.9 & 79.8 & 74.6 & 84.6 & 75.9 \\
snowflake-arctic-embed-l-v2.0   & \textit{0.5B} & 73.6 & 76.0 & 67.3 & 80.1 & 73.9 & 83.6 & 75.8 \\
\rowcolor{gray!10}
CodeRankEmbed                  & \textit{0.5B} & 71.7 & 82.7 & 82.5 & 90.5 & 76.6 & 92.7 & 82.8 \\
jina-embeddings-v2-base-code   & \textit{0.5B} & 73.4 & 86.5 & 76.9 & 91.1 & 77.9 & 90.1 & 82.7 \\
\rowcolor{gray!10}
Qwen3-Embedding-0.6B           & \textit{0.6B} & 76.9 & 85.2 & 83.9 & 92.4 & 76.8 & 93.4 & 84.8 \\
megacode-emb-0.5b-pt        & \textit{0.5B} & 77.1 & 82.6 & 84.9 & 92.8 & 78.3 & 95.9 & 85.3 \\
\rowcolor{gray!10}
\textbf{megacode-emb-0.5b-ft}
& \textit{0.5B}
& \textbf{79.2} & \textbf{88.2} & \textbf{90.1}
& \textbf{93.4} & \textbf{81.3} & \textbf{96.7}
& \textbf{88.2} \\
\addlinespace[2pt]
\midrule
codesage-large-v2              & \textit{1.5B} & 70.8 & 79.4 & 86.2 & 91.7 & 76.1 & 92.8 & 82.8 \\
\rowcolor{gray!10}
SFR-Embedding-Code-2B\_R       & \textit{2.0B} & 75.9 & 83.0 & 85.7 & 87.6 & 76.4 & 94.5 & 83.9 \\
inf-retriever-v1-1.5b          & \textit{1.5B} & 74.9 & 82.0 & 84.8 & 92.7 & 75.4 & 93.6 & 83.9 \\
\rowcolor{gray!10}
megacode-emb-1.5b-pt        & \textit{1.5B} & 79.6 & 86.6 & 90.2 & 93.6 & 77.2 & 96.8 & 87.3 \\
\textbf{megacode-emb-1.5b-ft}
& \textit{1.5B}
& \textbf{82.3} & \textbf{88.7} & \textbf{93.2}
& \textbf{94.1} & \textbf{81.3} & \textbf{97.8}
& \textbf{89.6} \\
\addlinespace[2pt]
\midrule
\rowcolor{gray!10}
jina-embeddings-v4-llm-code    & \textit{3B} & 71.9 & 80.7 & 77.6 & 82.6 & 67.7 & 86.0 & 77.8 \\
Qwen3-Embedding-4B             & \textit{4B} & 79.4 & 82.5 & 88.7 & 93.4 & 76.3 & 96.4 & 86.1 \\
\rowcolor{gray!10}
megacode-emb-3b-pt          & \textit{3B} & 80.9 & 86.2 & 90.8 & 93.7 & 79.7 & 96.8 & 88.0 \\
\textbf{megacode-emb-3b-ft}
& \textit{3B}
& \textbf{82.9} & \textbf{89.7} & \textbf{93.6}
& \textbf{94.3} & \textbf{82.4} & \textbf{97.5}
& \textbf{90.1} \\
\addlinespace[2pt]
\midrule
\rowcolor{gray!10}
inf-retriever-v1               & \textit{7B} & 75.4 & 83.3 & 81.9 & 91.8 & 76.2 & 93.7 & 83.7 \\
nomic-embed-code               & \textit{7B} & 75.2 & 83.5 & 89.5 & 90.0 & 76.8 & 96.4 & 85.2 \\
\rowcolor{gray!10}
Qwen3-Embedding-8B             & \textit{8B} & 78.7 & 80.5 & 89.4 & 93.5 & 77.1 & 96.3 & 85.9 \\
megacode-emb-7b-pt          & \textit{7B} & 80.9 & 86.5 & 92.4 & 94.0 & 79.5 & 97.0 & 88.4 \\
\rowcolor{gray!10}
\textbf{megacode-emb-7b-ft}
& \textit{7B}
& \textbf{83.3} & \textbf{90.5} & \textbf{94.5}
& \textbf{94.6} & \textbf{82.0} & \textbf{97.9}
& \textbf{90.5} \\
\bottomrule
\end{tabular}%
}
\end{table*}

\paragraph{Training Details.}

We train models at four scales: 0.5B, 1.5B, 3B, and 7B parameters, using consistent hyperparameters across scales where possible. For both stages, we use the following shared hyperparameters: 5{,}000 total training steps, an initial learning rate of $2 \times 10^{-5}$ with a linear warmup over the first 500 steps, weight decay of 0.01, gradient clipping with a maximum norm of 1.0, and mixed-precision training in \texttt{bfloat16}. The optimizer uses a linear learning rate scheduler with warmup and decay. During the pretraining stage, we use a global batch size of 8{,}192 to maximize positive sample diversity. For the fine-tuning stage with hard negatives, the batch size is set to 1{,}024, where each query is paired with one positive and one negative candidate. We leverage GradCache~\citep{grad_cache} to accumulate gradients over large batches without exceeding memory constraints, and use ZeRO-2~\citep{rajbhandari2020zero} from DeepSpeed to support model parallelism during 7B-scale training. All experiments are conducted on a single node with 8 NVIDIA H100 GPUs.


\section{Experiments}

In our experiments, we consider the following six benchmarks: CoSQA, CoSQA+, CSN-Orig, CSN-Adv, CSN-Query, and RepoQA (detailed statistics provided in Appendix~\ref{appendix:bench_stats}).  To address inconsistencies across existing benchmarks, we adopt a unified evaluation procedure based on a single instruction-tuned large language model, \texttt{Claude-Opus-4.6}, which serves
as a strong semantic judge. This provides a consistent notion of relevance across all datasets and enables well-defined cross-benchmark comparison.

For each query, we retrieve the top-10 candidate code snippets using normalized dot-product search in the embedding space of the evaluated model. These candidates are then passed to \texttt{Claude-Opus-4.6}, which assesses relevance under a fixed instruction prompt (Appendix~\ref{appendix:instruction}, Figure~\ref{fig:instruction}). Representative triplet examples illustrating how the judge distinguishes relevant from irrelevant cases are provided in Appendix~\ref{appendix:triplet_examples}
(Table~\ref{tab:triplets_sample}). Each (query, code) pair is re-annotated under the shared prompt, producing binary relevance labels applied uniformly across all datasets. This enables consistent computation of MRR@10 as our primary evaluation metric. We additionally report nDCG@10 results in Appendix~\ref{app:ndcg}. Results under the original benchmark labels, including the original human 0-3 relevance grades for CSN-Query, are reported in Appendix~\ref{app:original-label}. MegaCode embedding models remain competitive under the original labels but are not uniformly the best-performing models.

Our protocol is truncated at rank 10 rather than being an exhaustive annotation of each benchmark corpus. Judging every retrieved candidate through rank 10 is sufficient to compute MRR@10 and nDCG@10 exactly within this truncated protocol. For fixed retrieved rankings, extending annotation to top-100 would not change either metric at cutoff 10. Nevertheless, relevant documents may occur below rank 10 and are not covered by our judgments.

The models used for data construction and evaluation are deliberately separated. The training pipeline uses Qwen3-32B only to supervise the reranker on a limited set of comment-code pairs, and the resulting 1.5B reranker is then used for large-scale filtering and hard-negative mining. In contrast, all reported benchmark results are judged by \texttt{Claude-Opus-4.6} under a fixed evaluation prompt. Thus, the evaluation judge is not the same model used to construct the training data, reducing the risk that MegaCode is optimized for a self-referential labeling function rather than for general semantic relevance.

We evaluate our MegaCode Embedding models in both pre-trained form (\texttt{MegaCode-emb-[size]-pt}) and after fine-tuning (\texttt{MegaCode-emb-[size]-ft}) across four model scales ( 0.5B, 1.5B, 3B, and 7B parameters).
We compare MegaCode against three lexical baselines (naive TF-IDF with a standard whitespace tokenizer,
code-aware TF-IDF with a custom tokenizer to better handle code tokens, e.g., BaseModel'' $\to$ Base'', ``Model'' and code-aware BM25) and against state-of-the-art text
and code embedding models of various parameter sizes. For open-source text embedding models, we include Qwen3 Embeddings (0.6B, 4B and 8B parameters) ~\citep{zhang2025qwen3}, InfRetriever (1.5B and 7B parameters)~\citep{infly-ai_2025} and Jina-Embeddings v4 (3B)~\citep{gunther2025jina}. For open-source code embedding models, we consider Jina-Code v2 (0.5B)~\citep{gunther2023jina}, CodeRankEmbed (0.5B)~\citep{sureshcornstack} and the large variant of CodeSage (1.5B)~\citep{zhang2024code}.  We conduct ablation experiments to analyze the impact of data filtering strategies, backbone initialization, and loss function choices on retrieval performance. All results are reported in Appendix~\ref{sec:ablation} Table~\ref{tab:ablation}.

\section{Discussion}
\label{sec:discussion}
Our results highlight several important points for code search research. First, large-scale semantic data curation is an important lever in our
setup. Training on 192.9M reranker-filtered pairs yields strong
performance across all model sizes, and our ablations (section ~\ref{sec:ablation}) show that
unfiltered heuristic pairs underperform semantically filtered variants.
These results suggest that simply increasing the amount of heuristic
data is insufficient in our setting and that semantic curation is an
important complement to data and model scaling. 

Second, hard-negative fine-tuning provides large and consistent gains at every scale. Even after pre-training on hundreds of millions of positives, fine-tuning with reranker-mined near-miss negatives improves MRR by several points across datasets, suggesting that pre-training alone does not induce sufficiently sharp decision boundaries for retrieval. In practice, constructing challenging negatives appears as important as increasing backbone size, and it remains a key driver of robustness. 

Third, our results highlight a clear gap between benchmark families. Datasets with natural, user-written queries (CoSQA, CoSQA+, CSN-Query) remain substantially harder than docstring-derived benchmarks (CSN-Orig, CSN-Adv) and repository-style synthetic queries (RepoQA). While performance on docstring-based benchmarks often exceeds 0.90 MRR, user-query benchmarks exhibit lower scores and larger headroom, reflecting ambiguity, paraphrasing, and underspecified intent. This suggests that progress measured solely on docstring-based evaluation may overestimate real-world readiness, and motivates future benchmarks centered on realistic developer queries. 

Fourth, under our training recipe and evaluation protocols, semantic
filtering and hard-negative construction contribute gains comparable to
or larger than parameter scaling from 0.5B to 7B. In the benchmark
ablation, semantic filtering improves average MRR@10 by 1.7 points
(83.78 to 85.51), and hard-negative fine-tuning improves it by 2.5
points (85.51 to 88.05). In the main  evaluation, scaling
the fine-tuned model from 0.5B to 7B improves average MRR@10 by 2.3
points (88.2 to 90.5).



Finally, our unified evaluation protocol helps mitigate inconsistencies and incompleteness in existing benchmarks by re-annotating all models under the same instruction and judge, enabling fair cross-model comparisons under a shared definition of relevance.

\section{Related Work}\label{sec_related_work}

\textbf{Code Representation Learning}
Early work on code representation learning adapted language modeling objectives to source code, including models such as CodeBERT~\citep{feng-etal-2020-codebert} and GraphCodeBERT~\citep{guo2021graphcodebert} that incorporate code-specific pretraining signals and structural information. While effective on downstream understanding tasks, these approaches were not primarily designed for semantic code retrieval. More recent work explicitly targets text-code alignment using dual-encoder architectures trained with contrastive objectives (UniXCoder~\citep{guo-etal-2022-unixcoder}), enabling efficient similarity search in a shared embedding space. This paradigm has since been scaled with larger backbones and substantially larger corpora, leading to modern retrieval-oriented embedding models used in code intelligence systems. In particular, CodeSAGE trains specialized code encoders at scale using a multi-stage scheme with contrastive learning and hard example construction, producing strong off-the-shelf code representations for retrieval and related tasks~\citep{zhang2024code}.  In parallel, general-purpose embedding families such as Jina embeddings v4 and Qwen3-Embedding provide strong multilingual retrieval backbones that can be adapted to code search~\citep{gunther2025jina, zhang2025qwen3}, while retrieval-focused models such as InfRetriever target dense retrieval performance via supervised fine-tuning~\citep{infly-ai_2025}. Despite this progress, embedding quality is fundamentally limited by the semantic noise and coverage of the underlying training pairs. In practice, heuristic alignment (docstring-function pairing) often introduces mismatches and underspecified descriptions, motivating improved dataset construction and filtering strategies.

\textbf{Dataset Construction for Code Search}
Dataset quality is a key bottleneck for code retrieval. CodeSearchNet pairs docstrings with functions extracted via static analysis and remains a standard benchmark and training source, but it is relatively small and contains substantial semantic noise~\citep{husain2019codesearchnet}. Subsequent benchmarks such as CoSQA introduce more realistic user queries but still inherit incomplete relevance labels and one-to-one assumptions in many settings~\citep{huang2021cosqa}. Recent work has begun to emphasize higher-quality contrastive corpora for code retrieval. CoRNStack constructs a large-scale contrastive dataset via heuristic filtering and improved curation, and shows strong retrieval and reranking performance when training on curated pairs~\citep{sureshcornstack}. Compared to prior efforts, MegaCode pushes semantic curation further by training an LLM-supervised reranker and using it to filter hundreds of millions of candidate pairs, enabling much larger high-precision pretraining data and systematic hard-negative mining.


\textbf{LLM-as-a-judge evaluation}
LLM-as-a-judge evaluation has emerged as a practical alternative to brittle heuristics when relevance is inherently semantic and multi-answer. Prior studies show that strong instruction-tuned LLMs can approximate human judgments under carefully controlled prompts~\citep{sottana2023evaluation, zheng2023judging}. MegaCode follows this direction by re-annotating multiple benchmarks under a single shared instruction, enabling consistent cross-dataset comparisons and mitigating incompleteness in existing labels.

\section{Conclusion}\label{sec:conclusion}
We presented an end-to-end study of the code search problem, introducing the MegaCode dataset and a family of embedding models, together with a unified LLM-based evaluation methodology. Under this evaluation protocol, our approach achieves state-of-the-art performance across multiple benchmarks, highlighting the importance of semantic data curation and consistent semantic relevance judgments in our setting.
We hope that the released dataset, models, and evaluation framework will serve as a valuable resource for the research community. 

\section*{Limitations}




Our LLM judge is not perfect ground truth, and existing benchmark labels
are systematically incomplete. In our audit, 58.9\%-92.6\% of
candidates marked relevant by GPT-5.4 are absent from the original positive
labels. Our manual review covers only the $1{,}543$ pairs with original label $0$ and GPT-5.4 label $1$.  
We use Claude-Opus-4.6 with a fixed prompt as a consistent comparative protocol, not as validated human ground truth, and prompt-paraphrase sensitivity is left for future work. Evaluation is truncated at rank 10 over model-specific retrieved pools rather than a fixed, exhaustively annotated candidate set. 
We therefore scope our conclusions to this protocol and report original label nDCG@10 results in Appendix~F.

\clearpage

\bibliographystyle{plainnat}
\bibliography{paper}


\newpage
\appendix
\onecolumn

\makeatletter
\let\addcontentsline\H@addcontentsline
\makeatother 

\section*{Appendix}
\setcounter{tocdepth}{2} 
\tableofcontents

\clearpage

\section{LLM-as-a-judge} \label{appendix:instruction}

\subsection{System and user prompts for the judge LLM}

\begin{figure}[hbt]
\centering
\begin{minted}[fontsize=\footnotesize, breaklines]{python}
system_prompt = """A code snippet and a text query are given.
Answer "yes" if snippet is relevant to the query, "no" otherwise.
The code snippet is relevant to the query if it helps to answer the query either fully or partially.

### Example 1:
Query:
function that raises a number to a power

Code:
```
def f(x, p):
    return x ** p
```
Answer: yes
Explanation: function performs exactly what the user asks.

...
<other examples>
...
### Example 8:
Query:
#########################

Code:
```
    var jsonData = '{ "Method":"GeHotelAmenity"}';
    var resGeHotelAmenity = callAjax(urlToHandler, jsonData, false);
    if (resGeHotelAmenity.Status == 1) {
        allHotelAmenityData = resGeHotelAmenity.Data;
    }
    else {
        Admin.Modal("Error", resGeHotelAmenity.Message);
    }
}
```
Answer: no
Explanation: query is not informative. Each code snippet must be classified as negative to such query.

Answer with a single word without any comments and explanation."""

user_prompt = """Query:
{query}

Code:
```
{code}
```"""
\end{minted}
\caption{System and user prompts for the judge LLM.}
\label{fig:instruction}
\end{figure}

\subsection{Additional audit results}
\label{app:llm_validation}

Table~\ref{tab:confusion_original_qwen} reports the complete comparison between the original benchmark labels and Qwen3-32B judgments for the 11{,}861-pair audit sample introduced in Section~\ref{sec_motiv}. These results complement the GPT-5.4 analysis and the targeted manual review presented in Section~\ref{sec_motiv}.


\begin{table}[htbp]
\centering
\small
\caption{Original benchmark labels versus Qwen3-32B judgments on 11{,}861 pairs. The shaded column shows candidate hidden positives. The final column reports their share among Qwen-positive pairs.}
\label{tab:confusion_original_qwen}
\setlength{\tabcolsep}{4.5pt}
\begin{tabular}{lrrrrrr}
\toprule
& & \multicolumn{2}{c}{Original label: 0} & \multicolumn{2}{c}{Original label: 1} & \\
\cmidrule(lr){3-4}\cmidrule(lr){5-6}
Benchmark & Pairs & Qwen: 0 & \cellcolor{blue!7}\textbf{Qwen: 1} & Qwen: 0 & Qwen: 1 & \shortstack{Hidden candidates\\among Qwen-positive (\%)} \\
\midrule
CoSQA     & 1,954 & 1,488 & \cellcolor{blue!7}422          & 15 & 29  & 93.6 \\
CoSQA+    & 2{,}000  & 1{,}597 & \cellcolor{blue!7}349     & 3  & 51  & 87.2 \\
CSN-Adv   & 1,989 & 1,412 & \cellcolor{blue!7}545          & 4  & 28  & 95.1 \\
CSN-Orig  & 1,999 & 1,730 & \cellcolor{blue!7}237          & 1  & 31  & 88.4 \\
CSN-Query & 1,977 & 1,663 & \cellcolor{blue!7}166          & 43 & 105 & 61.3 \\
RepoQA    & 1,942 & 1,472 & \cellcolor{blue!7}432          & 3  & 35  & 92.5 \\
\midrule
\textbf{All} & \textbf{11{,}861} & \textbf{9{,}362} & \cellcolor{blue!7}\textbf{2{,}151} & \textbf{69} & \textbf{279} & \textbf{88.5} \\
\bottomrule
\end{tabular}
\end{table}

\section{Dataset}\label{appendix:datasets}

\subsection{Data sample  from the MegaCode dataset}\label{appendix:data_sample}

We provide a representative example from the MegaCode dataset. The original source file can be retrieved from
\texttt{https://raw.githubusercontent.com/\{repo\_name\}/\{revision\_id\}\{path\}}.
Its SHA-1 hash should match \texttt{\{blob\_id\}}. The field \texttt{original\_snippet} contains the original code span,
while \texttt{snippet} is the same span with comments removed.

\begin{figure}[H]
\centering
\begin{minted}[fontsize=\footnotesize, breaklines]{json}
{
    "comment": "pushes elements to the front / end",
    "snippet": "@Test\n    public void pushfrontend()\n    {...}",
    "original_snippet": "@Test\n    public void pushfrontend()\n    {...}",
    "repo_name": "LightJason/Java-Action-ListSetTuple",
    "branch_name": "refs/heads/master",
    "revision_id": "29edab0997385c42974dcb6b5ca2757f1bb0a401",
    "path": "/src/test/java/org/lightjason/agentspeak/action/listsettuple/TestCAction
    CollectionList.java",
    "blob_id": "ac506bebadedcf54df7dc4eeb98f3a1cde3167a6",
    "scope": "public final class TestCActionCollectionList extends IBaseTest\n",
    "identifier": "pushfrontend",
    "start_byte": 19290,
    "end_byte": 20142,
    "start_point": [541, 4],
    "end_point": [569, 5],
    "language": "Java"
}
\end{minted}
\caption{A representative sample from the MegaCode dataset.}
\label{fig:data_sample}
\end{figure}

\subsection{(text, code) pairs statistics for various programming languages}\label{appendix:pairs_stats}

Table~\ref{tab:pairs_stats} reports the number of extracted (text, code) pairs by programming language for MegaCode and two widely used curated corpora (CodeSearchNet and CoRNStack). MegaCode covers 14 languages and is substantially larger than prior resources. For example, in Python we collect 44.9M pairs compared to 457k in CodeSearchNet, and overall MegaCode contains 192.9M pairs versus 2M in CodeSearchNet and 21.2M in CoRNStack. This scale enables training embedding models with substantially broader semantic and syntactic coverage across languages, while still relying on semantic filtering to control noise.

\begin{table}[h]
\caption{Dataset (text, code) pairs statistics.}
\label{tab:pairs_stats}
\centering
\resizebox{\textwidth}{!}{
\begin{tabular}{l c c c c c c c c c c c c c c c}
\hline
Dataset & C & C\# & C++ & Go & Java & JS & Kotlin & Lua & PHP & Python & R & Ruby & Rust & TS & Total \\
\hline
CSN 
& -- & -- & -- 
& 346k & 496k & 138k & -- & -- & 578k & 457k & -- & 53k & -- & -- & 2m \\

CornStack 
& -- & -- & -- 
& 2m & 3m & 2.3m & -- & -- & 3m & 10m & -- & 0.9m & -- & -- & 21.2m \\

MegaCode  
& 10m & 29m & 13.3m 
& 4m & 40.3m & 12.6m & 1.9m & 1.2m & 25.7m & 44.9m & 1.4m & 3m & 776k & 4.2m & 192.9m \\
\hline
\end{tabular}
}
\end{table}

\subsection{Random examples of (comment, function) pairs}\label{appendix:pairs_sample}

Table~\ref{tab:pairs_sample} presents randomly sampled reranker-filtered positive (comment, function) pairs; only the function signatures are shown for brevity. Many pairs are \emph{easy positives}, where a short comment directly specifies the function’s intent (e.g., ``joining all answers in a simple string''). Others reflect common repository patterns such as tooling-generated boilerplate, mixed natural languages (including non-English comments), and comments that reference external APIs or documentation (e.g., \texttt{@link WifiManager\#getSoftApConfiguration()}). These samples motivate our augmentation strategy during training: we randomly remove function signatures with probability 0.5 to reduce reliance on surface lexical cues (e.g., function names) and encourage the model to ground relevance in the function body.

\begin{table}[H]
\caption{Random examples of reranker-filtered (comment, function) pairs.}
\label{tab:pairs_sample}
\centering
\begin{tabular}{|l|l|}
\hline
\textbf{comment} & \textbf{signature} \\ \hline

\begin{minipage}{0.45\textwidth}
\begin{minted}[fontsize=\small, breaklines, escapeinside=||]{text}
joining all |\textcolor{red}{answers}| in a simple string
\end{minted}
\end{minipage}
&
\begin{minipage}{0.45\textwidth}
\begin{minted}[fontsize=\small, breaklines, escapeinside=||]{text}
def group|\textcolor{red}{Answers}|(group):
\end{minted}
\end{minipage} \\ \hline

\begin{minipage}{0.45\textwidth}
\begin{minted}[fontsize=\small, breaklines, escapeinside=||]{text}
This method was generated by MyBatis Generator.
This method returns the value of the database column md_attchments.|\textcolor{red}{secretgrade}|
\end{minted}
\end{minipage}
&
\begin{minipage}{0.45\textwidth}
\begin{minted}[fontsize=\small, breaklines, escapeinside=||]{text}
public Integer get|\textcolor{red}{Secretgrade}|()
\end{minted}
\end{minipage} \\ \hline

\begin{minipage}{0.45\textwidth}
\begin{minted}[fontsize=\small, breaklines, escapeinside=||]{text}
Create the current list of |\textcolor{red}{Genius}|Hub |\textcolor{red}{objects}| (zones/devices).
\end{minted}
\end{minipage}
&
\begin{minipage}{0.45\textwidth}
\begin{minted}[fontsize=\small, breaklines, escapeinside=||]{text}
def populate_|\textcolor{red}{objects}|(
    obj_list, obj_key, obj_by_id, |\textcolor{red}{Genius}|Object
) -> Tuple[List, Dict]
\end{minted}
\end{minipage} \\ \hline

\begin{minipage}{0.45\textwidth}
\begin{minted}[fontsize=\small, breaklines, escapeinside=||]{text}
Method |\textcolor{red}{get}| sold |\textcolor{red}{product}| by when |\textcolor{red}{product}| is not there
\end{minted}
\end{minipage}
&
\begin{minipage}{0.45\textwidth}
\begin{minted}[fontsize=\small, breaklines, escapeinside=||]{text}
@Test
public void |\textcolor{red}{get}|By|\textcolor{red}{Product}|Null() throws Exception
\end{minted}
\end{minipage} \\ \hline

\begin{minipage}{0.45\textwidth}
\begin{minted}[fontsize=\small, breaklines, escapeinside=||]{text}
see {@link WifiManager
#|\textcolor{red}{getSoftApConfiguration}|()}
config
\end{minted}
\end{minipage}
&
\begin{minipage}{0.45\textwidth}
\begin{minted}[fontsize=\small, breaklines, escapeinside=||]{text}
@NonNull
@Override
public SoftApConfiguration |\textcolor{red}{getSoftApConfiguration}|()
\end{minted}
\end{minipage} \\ \hline

\begin{minipage}{0.45\textwidth}
\begin{minted}[fontsize=\footnotesize, breaklines, escapeinside=||]{text}
Sélectionne et retourne les modèles de styles ainsi que le contenu HTML du corps en fonction du contexte
\end{minted}
\end{minipage}
&
\begin{minipage}{0.45\textwidth}
\begin{minted}[fontsize=\small, breaklines, escapeinside=||]{text}
function chooseBody($get, $kind)
\end{minted}
\end{minipage} \\ \hline

\begin{minipage}{0.45\textwidth}
\begin{minted}[fontsize=\small, breaklines, escapeinside=||]{text}
calculate longitude index in wrapped range [0, 360)
\end{minted}
\end{minipage}
&
\begin{minipage}{0.45\textwidth}
\begin{minted}[fontsize=\small, breaklines, escapeinside=||]{text}
interpolate(lambda: number, phi: number)
\end{minted}
\end{minipage} \\ \hline

\begin{minipage}{0.45\textwidth}
%
\begin{CJK}{UTF8}{gkai}
学生列表 
\end{CJK}
%
\end{minipage}
&
\begin{minipage}{0.45\textwidth}
\begin{minted}[fontsize=\small, breaklines, escapeinside=||]{text}
getStudentList(para)
\end{minted}
\end{minipage} \\ \hline

\begin{minipage}{0.45\textwidth}
\begin{minted}[fontsize=\small, breaklines, escapeinside=||]{text}
|\textcolor{red}{Update}| properties of this object
\end{minted}
\end{minipage}
&
\begin{minipage}{0.45\textwidth}
\begin{minted}[fontsize=\small, breaklines, escapeinside=||]{text}
def |\textcolor{red}{update}|!(**args)
\end{minted}
\end{minipage} \\ \hline

\begin{minipage}{0.45\textwidth}
\begin{minted}[fontsize=\small, breaklines, escapeinside=||]{text}
|\textcolor{red}{Prints}| all |\textcolor{red}{information}| from |\textcolor{red}{service}| object
\end{minted}
\end{minipage}
&
\begin{minipage}{0.45\textwidth}
\begin{minted}[fontsize=\small, breaklines, escapeinside=||]{text}
void |\textcolor{red}{Service}|::|\textcolor{red}{printInformation}|()
\end{minted}
\end{minipage} \\ \hline
\end{tabular}
\end{table}

\section{Evaluation Benchmarks}\label{appendix:bench_stats}


We consider six benchmarks covering different query types and languages:

\textbf{CoSQA} \citep{huang2021cosqa}: 500 natural language queries (mostly user questions) originally from Bing, each with at least one relevant code snippet (focused on Python). We consider the entire set of candidate code snippets (6,267 in total) for retrieval.

\textbf{CoSQA+} \citep{gong2024cosqa+}: 125 multi-choice coding questions, also from search engine queries, with 992 candidate code snippets. Each query might have multiple relevant answers.

\textbf{CSN-Orig} (CodeSearchNet original) \citep{husain2019codesearchnet}: The standard CodeSearchNet evaluation with queries being function docstrings. We use the combined pool of code from 6 languages (100,529 total snippets). In the original setting, each query considered 1,000 candidates, but here we evaluate on the full pool for consistency.

 \textbf{CSN-Adv} A variant of CodeSearchNet where each query’s pool is the full set of codes in that language (we use the splits from CodeXGLUE \citep{lu2021codexglue} but remove the 1k limit, resulting in 19,210 queries and code snippets in Python for instance). This is a more challenging setting (“adversarial”) since the model must search the entire index.

 \textbf{CSN-Query} (CodeSearchNet Challenge benchmark, also known as CSN99) 99 real-world developer queries paired with the CodeSearchNet corpus across 6 languages (Ruby, JS, Go, Python, Java, PHP), with the top-10 snippets per language forming a 2,874-candidate pool.

 \textbf{RepoQA} \citep{liu2024repoqa}: 600 queries designed for repository-level code Q\&A, with 8,721 code snippets extracted from multiple languages (up to 769 candidates per query on average). Queries often require understanding of code context or multiple files. A representative example is provided in Figure~\ref{fig:repoqa_sample}.

\begin{figure}[H]
\centering
\begin{minted}[fontsize=\footnotesize, breaklines, escapeinside=||]{text}
1. **Purpose**: |\textcolor{red}{To combine adjacent strings into a single string within a line of code, ensuring that the merged result is syntactically correct.}|
2. **Input**: A line of code and a list of indices indicating the starting points of groups of strings to be merged.
3. **Output**: A modified line of code with the specified groups of strings merged, or an error if the merge cannot be performed.
4. **Procedure**:
   - The function iterates over the provided indices, each representing the start of a group of adjacent strings.
   - For each index, it checks if the group of strings can be merged without violating syntax rules.
   - If valid, it merges the strings and updates a dictionary with the new string and its position.
   - If no strings can be merged, it returns an error.
   - Otherwise, it constructs a new line of code with the merged strings and any remaining elements from the original line, including comments.
\end{minted}
\caption{Function description from \textbf{RepoQA}. Parsed query is highlighted in red.}
\label{fig:repoqa_sample}
\end{figure}

These benchmarks vary in query formulation, corpus size, programming languages, and annotation policies, making it imperative to unify evaluation under a shared semantic standard. Table~\ref{tab:benchmarks} summarizes the six benchmarks used in our evaluation, including the number of queries, the size of the candidate code pool, and the covered languages. To ensure comparability across datasets with heterogeneous original protocols, we adopt a unified evaluation setting: for each benchmark, we treat \emph{all} code snippets in the corresponding pool as retrieval candidates for \emph{every} query, and we re-annotate the top-$10$ retrieved results using a single LLM judge under a fixed instruction prompt. This standardization removes dataset-specific heuristics (e.g., fixed 1k candidate subsets or single ground-truth assumptions) and yields relevance labels that are consistent across benchmarks.

\begin{table*}[h]
\caption{Summary of evaluation benchmarks. We unify the evaluation by treating all code snippets in the pool as candidates for each query and using a single LLM annotator for relevance.}
\label{tab:benchmarks}
\begin{center}
\begin{tabular}{lrrc}
\toprule
Benchmark & \#Queries & \#Code Snippets & Languages \\
\midrule
CoSQA      & 500   & 6,267   & Python \\
CoSQA+     & 125   & 992     & Python \\
CSN-Orig   & 100,529 & 100,529 & 6 (Ruby, JS, Go, Python, Java, PHP) \\
CSN-Adv    & 19,210  & 19,210  & Python (full) \\
CSN-Query  & 99    & 2,874   & 6 (Ruby, JS, Go, Python, Java, PHP) \\
RepoQA     & 600   & 8,721   & 6 (C++, Java, JS, Python, Ruby, TS) \\
\bottomrule
\end{tabular}
\end{center}
\vspace{-1em}
\end{table*}

\subsection{Triplet examples}\label{appendix:triplet_examples}

Table~\ref{tab:triplets_sample} presents representative triplet examples
(\emph{query}, \emph{positive}, \emph{negative}) used to illustrate how the model distinguishes relevant from irrelevant cases.

\begin{table}[H]
\centering
\scriptsize
\caption{Triplet samples}
\label{tab:triplets_sample}
\begin{tabular}{|c|c|c|}
\hline
\textbf{query} & \textbf{positive} & \textbf{negative} \\
\hline

\begin{minipage}{0.3\textwidth}
\begin{minted}[breaklines]{text}
convert negative integers into their 2's complement of their (positive) magnitude
\end{minted}
\end{minipage}
&
\begin{minipage}{0.3\textwidth}
\begin{minted}[breaklines]{java}
    if (value < 0) {
        value *= -1;
        value = ~value;
        value += 1;
        return value;
    } else {
        return value;
    }
}
\end{minted}
\end{minipage}
&
\begin{minipage}{0.3\textwidth}
\begin{minted}[breaklines]{python}
def inc(n):
    return -~n
\end{minted}
\end{minipage}
\\ \hline

\begin{minipage}{0.3\textwidth}
\begin{minted}[breaklines]{text}
Append a close model entry to the journal.
This instructs Revit to close the currently open model.
\end{minted}
\end{minipage}
&
\begin{minipage}{0.3\textwidth}
\begin{minted}[breaklines]{python}
class JournalMaker(object):
def close_model(self):
        self._add_entry(
templates.FILE_CLOSE)
\end{minted}
\end{minipage}
&
\begin{minipage}{0.3\textwidth}
\begin{minted}[breaklines]{python}
def CloseModelBrowser():
\end{minted}
\end{minipage}
\\ \hline
\end{tabular}
\end{table}

\section{Additional Retrieval Metrics}\label{app:ndcg}

Table~\ref{tab:ndcg} reports nDCG@10 for the same models as Table~\ref{tab:main-results}. The relative ordering of models is consistent with MRR@10: MegaCode embedders outperform prior baselines at every scale under both metrics.
\begin{table*}[hbt]
\caption{Retrieval performance (nDCG@10 ($\uparrow$), in \%) under the unified LLM-judged evaluation protocol with Claude-Opus-4.6 as the judge. Best results within each size block are shown in \textbf{bold}.}
\label{tab:ndcg}
\centering
\small
\resizebox{\textwidth}{!}{%
\begin{tabular}{lcccccc|c}
\toprule
\rowcolor{gray!30}
Model & Parameters & CoSQA & CSN-Adv & CSN-Orig & CSN-Query & RepoQA & Avg \\
\midrule
\rowcolor{gray!10}
\multicolumn{8}{l}{\textit{Lexical baselines}}\\
TF-IDF (naive)       &      & 23.6&	16.0&	33.0&	41.0&	26.4	& 28.0 \\
\rowcolor{gray!10}
TF-IDF (code-aware)  &      &  26.8 &	23.4&	44.6	&50.0	&37.1&	36.4\\
BM25 (code-aware) & &28.6	&24.0&	41.7&	53.6&	37.1&	37.0 \\
\addlinespace[2pt]
\midrule
\rowcolor{gray!10}
SFR-Embedding-Code-400M\_R          & \textit{0.4B}  & 51.9 & 41.4 & 45.1 & 63.8 & 63.3 & 53.1 \\
snowflake-arctic-embed-l-v2.0       & \textit{0.5B}  & 52.8 & 40.4 & 45.4 & 63.8 & 62.9 & 53.1 \\
\rowcolor{gray!10}
CodeRankEmbed                       & \textit{0.5B}  & 48.9 & 53.4 & 60.1 & 65.0 & 70.1 & 59.5 \\
jina-embeddings-v2-base-code        & \textit{0.5B}  & 56.2 & 51.3 & 63.0 & 68.3 & 69.2 & 61.6 \\
\rowcolor{gray!10}
Qwen3-Embedding-0.6B                & \textit{0.6B}  & 59.2 & 57.3 & 63.8 & 66.7 & 71.5 & 63.7 \\
megacode-emb-0.5b-pt             & \textit{0.5B}  & 58.9 & 57.6 & 65.5 & 69.8 & 75.1 & 65.4 \\
\rowcolor{gray!10}
\textbf{megacode-emb-0.5b-ft}    & \textit{0.5B}  & \textbf{63.6} & \textbf{67.3} & \textbf{68.8} & \textbf{73.2} & \textbf{79.2} & \textbf{70.4} \\
\addlinespace[2pt]
\midrule
codesage-large-v2                   & \textit{1.5B}  & 49.6 & 56.5 & 59.9 & 59.1 & 70.3 & 59.1 \\
\rowcolor{gray!10}
SFR-Embedding-Code-2B\_R            & \textit{2.0B}  & 57.1 & 59.5 & 49.7 & 67.5 & 73.0 & 61.4 \\
inf-retriever-v1-1.5b               & \textit{1.5B}  & 54.9 & 57.8 & 64.4 & 64.7 & 72.6 & 62.9 \\
\rowcolor{gray!10}
megacode-emb-1.5b-pt             & \textit{1.5B}  & 61.6 & 65.5 & 67.3 & 69.7 & 77.4 & 68.3 \\
\textbf{megacode-emb-1.5b-ft}    & \textit{1.5B}  & \textbf{66.5} & \textbf{73.4} & \textbf{70.8} & \textbf{73.9} & \textbf{81.5} & \textbf{73.2} \\
\addlinespace[2pt]
\midrule
\rowcolor{gray!10}
jina-embeddings-v4-llm-code         & \textit{3B}    & 52.3 & 49.9 & 53.7 & 54.0 & 64.3 & 54.8 \\
Qwen3-Embedding-4B                  & \textit{4B}    & 61.9 & 62.4 & 65.7 & 67.1 & 75.6 & 66.5 \\
\rowcolor{gray!10}
megacode-emb-3b-pt               & \textit{3B}    & 62.6 & 66.4 & 67.5 & 71.1 & 77.8 & 69.1 \\
\textbf{megacode-emb-3b-ft}      & \textit{3B}    & \textbf{67.7} & \textbf{73.8} & \textbf{71.3} & \textbf{74.2} & \textbf{81.8} & \textbf{73.8} \\
\addlinespace[2pt]
\midrule
\rowcolor{gray!10}
nomic-embed-code                    & \textit{7B}    & 54.1 & 63.1 & 50.7 & 66.5 & 74.9 & 61.9 \\
inf-retriever-v1                    & \textit{7B}    & 56.2 & 54.8 & 64.1 & 67.3 & 73.1 & 63.1 \\
\rowcolor{gray!10}
Qwen3-Embedding-8B                  & \textit{8B}    & 60.7 & 64.3 & 66.0 & 67.3 & 75.5 & 66.8 \\
megacode-emb-7b-pt               & \textit{7B}    & 63.3 & 68.1 & 68.0 & 71.6 & 78.4 & 69.9 \\
\rowcolor{gray!10}
\textbf{megacode-emb-7b-ft}      & \textit{7B}    & \textbf{69.2} & \textbf{76.0} & \textbf{72.3} & \textbf{74.8} & \textbf{82.8} & \textbf{75.0} \\
\bottomrule
\end{tabular}
}
\end{table*}

\begin{table*}[h]
\caption{Ablation results (MRR@10, \%) for data filtering (top), backbone
choice (middle, 0.5B model), and loss variants (bottom, pre-training and
fine-tuning).}
\label{tab:ablation}
\centering
\begin{small}
\begin{tabular}{lcccccc}
\toprule
\rowcolor{gray!30}
 & CoSQA & CSN-Adv & CSN-Orig & CSN-Query & RepoQA & Avg \\
 \midrule
 \rowcolor{gray!10}
\multicolumn{7}{c}{\textit{Data Filtering Strategy}} \\

\midrule
No Filtering         & 75.32 & 81.78 & 88.88 & 78.87 & 94.06 & 83.78 \\
CF ($n=1e4,k=2$) & 76.62 & 82.71 & 89.15 & 78.62 & 95.73 & 84.56 \\
CF ($n=1e6,k=2$) & 77.28 & 82.20 & 89.09 & 76.83 & 95.71 & 84.22 \\
CF ($n=1e4,k=10$) & 75.67 & 81.04 & 88.87 & 78.89 & 94.37 & 83.77 \\
CF ($n=1e6,k=10$) & 75.27 & 81.06 & 88.89 & 78.05 & 94.69 & 83.59 \\
LLM (qwen3-4b) & 77.53 & \textbf{85.37} & \textbf{89.63} & 79.44 & 95.81 & \textbf{85.56} \\
Reranker (Ours) & \textbf{77.95} & 83.73 & 89.45 & \textbf{80.60} & \textbf{95.83} & 85.51 \\
\midrule[0.65pt]
 \rowcolor{gray!10}
\multicolumn{7}{c}{\textit{Backbone Initialization (0.5B model)}} \\
\midrule
qwen2.5-0.5b & 76.99 & 82.58 & 88.72 & 79.13 & 95.05 & 84.49 \\
qwen3-0.6b-base  & 77.10 & \textbf{84.43} & 89.17 & 79.23 & \textbf{96.32} & 85.25 \\
qwen2.5-coder-0.5b (Ours) & \textbf{77.95} & 83.73 & \textbf{89.45} & \textbf{80.60} & 95.83 & \textbf{85.51} \\
\midrule[0.65pt]
 \rowcolor{gray!10}
\multicolumn{7}{c}{\textit{Loss Function (pre-training)}} \\
\midrule
GTE & 79.93 & 84.62 & 89.24 & 78.43 & 95.53 & 85.55 \\
InfoNCE & 79.81 & \textbf{85.46} & \textbf{89.75} & \textbf{78.87} & 95.85 & \textbf{85.95} \\
qwen3-emb loss (margin=0.1) & 79.34 & 84.10 & 89.15 & 78.36 & 95.10 & 85.21 \\
qwen3-emb loss (margin=0)   & 79.10 & 84.13 & 89.11 & 78.40 & 95.10 & 85.17 \\
CLIP (Ours) & \textbf{80.35} & 84.36 & 89.56 & 78.58 & \textbf{96.01} & 85.77 \\
\midrule[0.65pt]
\rowcolor{gray!10}
\multicolumn{7}{c}{\textit{Loss Function (fine-tuning)}} \\
\midrule

GTE & 81.97 & 88.58 & 90.20 & 81.34 & 96.41 & 87.70 \\
KL & \textbf{84.16} & 87.91 & 90.06 & 81.82 & 96.40 & \textbf{88.07} \\
GTE + KL & 82.63 & 88.44 & 90.28 & 82.04 & 96.73 & 88.03 \\
CLIP (Ours) & 81.66 & \textbf{89.10} & \textbf{90.66} & \textbf{82.09} & \textbf{96.73} & 88.05 \\
\bottomrule
\end{tabular}
\end{small}
\end{table*}

\section{Ablation Study}
\label{sec:ablation}

\paragraph{Data filtering strategies.} 

We compare four approaches for constructing the training set, keeping all other settings fixed.
(1) No Filtering uses all heuristic comment-code pairs after deduplication, resulting in a very large and noisy dataset.
(2) Consistency Filtering (CF) follows \citet{Wang2024} with different choices of $n \in \{10^4, 10^6\}$ and $k \in \{2, 10\}$.
(3) LLM filtering uses \texttt{qwen3-4b} with a custom prompt (Appendix~\ref{appendix:instruction}, Figure~\ref{fig:instruction}) to classify each pair as valid or invalid.
(4) Reranker filtering is our default approach, where a trained reranker scores and selects pairs. 

From the top block of Table~\ref{tab:ablation}, the unfiltered baseline obtains 83.78
average MRR@10. LLM filtering and reranker filtering improve this result to
85.56 and 85.51, respectively, corresponding to gains of 1.78 and 1.73
points. The effect of consistency filtering depends on its hyperparameters:
changes relative to No Filtering range from $-0.19$ to $+0.78$ points, and
two of the four CF settings do not improve over the unfiltered baseline.
Increasing $n$ from $10^4$ to $10^6$ lowers average MRR@10 for both values
of $k$.

Among filtering methods, LLM filtering and our reranker achieve the best
average performance (85.56 and 85.51, respectively). We adopt the
reranker-based filter as our default because it achieves comparable quality
with a substantially smaller model (1.5B versus 4B for Qwen3-4B), making it
more efficient and scalable.

\paragraph{Backbone Initialization.}
We compare three 0.5B-scale initializations: Qwen2.5-0.5B,
Qwen2.5-Coder-0.5B, and Qwen3-0.6B-Base. Results in the middle block of
Table~\ref{tab:ablation} show that the code-specialized backbone outperforms both generic
initializations. In particular, Qwen2.5-Coder-0.5B achieves the best overall
performance (85.51 average MRR@10), compared with 85.25 for Qwen3-0.6B-Base
and 84.49 for Qwen2.5-0.5B, indicating that code-aware pretraining provides
a strong foundation for retrieval.

\paragraph{Loss functions for pre-training.}
We evaluate several contrastive objectives during pre-training, including GTE~\citep{li2023towards}, InfoNCE~\citep{oord2018representation}, Qwen3 embedding losses~\citep{zhang2025qwen3}, and CLIP loss~\citep{radford2021learning}. 
As shown in the third block of Table~\ref{tab:ablation}, differences are relatively small, with all methods lying within a band of approximately 0.8 MRR points. This suggests that pre-training is relatively robust to the exact contrastive formulation under our in-batch training setup.

\paragraph{Loss functions for fine-tuning.}
Finally, we study fine-tuning objectives in the bottom block of Table~\ref{tab:ablation}.
All fine-tuning losses improve over pre-training alone. KL, GTE+KL, and
CLIP yield similar average MRR@10 values of 88.07, 88.03, and 88.05,
respectively. CLIP achieves the best or tied-best result on CSN-Adv,
CSN-Orig, CSN-Query, and RepoQA, while KL obtains the highest CoSQA score
and the highest average by a margin of 0.02 points. These results indicate
that the CLIP-style objective is competitive with KL-based alternatives.

\paragraph{One-stage teacher-score distillation.}
The KL and GTE+KL variants in Table~\ref{tab:ablation} modify only the hard-negative fine-tuning objective after contrastive pre-training. They do not test whether stages B and C can be collapsed into a single full-corpus teacher-score distillation stage. We have not evaluated such direct one-stage distillation. For large-scale pre-training, we chose high-precision binary filtering followed by in-batch contrastive learning because it scales naturally to 192.9M pairs and does not require treating cross-encoder scores as globally calibrated targets across 14 programming languages. A controlled study of teacher-score calibration, loss formulation, and compute allocation for one-stage distillation is left for future work. To facilitate this direction, we release the teacher scores for the 680k fine-tuning set, scores for a large pre-training subset, the reranker checkpoint, and the scoring script.

Overall, the ablations show that (i) LLM-based and reranker-based semantic
filtering improve over the unfiltered baseline in our setup, (ii) the
code-specialized backbone performs best among the compared initializations,
and (iii) CLIP, KL, and GTE+KL achieve comparable fine-tuning performance.

\section{Original-label Evaluation}
\label{app:original-label}

We report nDCG@10 under the original benchmark annotations for five benchmarks. For CSN-Query, we directly use the original human-annotated 0-3 relevance grades as graded relevance; this differs from the binarization used for the label audit in Section~2. The other benchmarks use their original relevance labels.

\begin{table}[H]
\centering
\caption{Retrieval performance under the original benchmark labels
(nDCG@10, \%, $\uparrow$). Bold marks the highest score in each column
within each parameter-size group.}
\label{tab:original-label-ndcg}
\resizebox{\textwidth}{!}{%
\begin{tabular}{llrrrrrr}
\toprule
Model & Parameters & CoSQA & CSN-Adv & CSN-Orig & CSN-Query & RepoQA & Avg \\
\midrule
\multicolumn{8}{l}{\emph{Lexical baselines}} \\
TF-IDF (naive) & -- & 22.9 & 11.5 & 44.5 & 53.2 & 19.3 & 30.3 \\
TF-IDF (code-aware) & -- & 28.7 & 20.3 & 63.4 & 67.2 & 33.5 & 42.6 \\
BM25 (code-aware) & --
  & 31.9 & 21.9 & 63.7
  & 69.9 & 35.3 & 44.5 \\
\midrule
SFR-Embedding-Code-400M\_R & 0.4B
  & 60.7 & 33.7 & 78.3 & 79.9 & 69.7 & 64.4 \\
snowflake-arctic-embed-l-v2.0 & 0.5B
  & 63.5 & 33.2 & 78.4 & 81.6 & 68.1 & 65.0 \\
CodeRankEmbed & 0.5B
  & 65.1 & 53.9 & 89.5 & 80.6 & 81.0 & 74.0 \\
jina-embeddings-v2-base-code & 0.5B
  & \textbf{73.9} & 42.1 & 88.5 & 79.7 & 77.4 & 72.3 \\
Qwen3-Embedding-0.6B & 0.6B
  & 69.7 & 51.8 & 90.7 & \textbf{82.2} & 81.4 & \textbf{75.2} \\
megacode-emb-0.5b-pt & 0.5B
  & 65.4 & 54.2 & \textbf{91.0} & 81.5 & 82.0 & 74.8 \\
megacode-emb-0.5b-ft & 0.5B
  & 60.6 & \textbf{56.3} & 90.8 & 80.4 & \textbf{83.3} & 74.3 \\
\midrule
codesage-large-v2 & 1.5B
  & 59.2 & 59.9 & 90.5 & 70.2 & 81.4 & 72.2 \\
SFR-Embedding-Code-2B\_R & 2.0B
  & 63.5 & 52.8 & 86.5 & \textbf{81.3} & 82.7 & 73.4 \\
inf-retriever-v1-1.5b & 1.5B
  & 61.1 & 54.2 & 91.3 & 78.8 & 82.1 & 73.5 \\
megacode-emb-1.5b-pt & 1.5B
  & \textbf{63.6} & \textbf{62.7} & \textbf{92.4}
  & 81.2 & \textbf{86.2} & \textbf{77.2} \\
megacode-emb-1.5b-ft & 1.5B
  & 59.4 & 62.2 & 91.6 & 80.8 & 85.9 & 76.0 \\
\midrule
jina-embeddings-v4-llm-code & 3B
  & 49.9 & 39.4 & 76.1 & 60.7 & 65.1 & 58.2 \\
Qwen3-Embedding-4B & 4B
  & \textbf{71.1} & 61.3 & \textbf{92.6}
  & 80.7 & 86.1 & \textbf{78.4} \\
megacode-emb-3b-pt & 3B
  & 62.4 & \textbf{63.6} & 92.5
  & \textbf{82.6} & \textbf{86.8} & 77.6 \\
megacode-emb-3b-ft & 3B
  & 59.8 & 62.7 & 92.1 & 81.2 & 85.7 & 76.3 \\
\midrule
inf-retriever-v1 & 7B
  & 62.6 & 49.0 & 89.2 & \textbf{84.5} & 80.5 & 73.2 \\
nomic-embed-code & 7B
  & 66.0 & 63.1 & 89.7 & 81.2 & 87.8 & 77.6 \\
Qwen3-Embedding-8B & 8B
  & \textbf{72.6} & 61.2 & 92.9 & 80.7 & 85.9 & \textbf{78.7} \\
megacode-emb-7b-pt & 7B
  & 62.5 & \textbf{67.3} & \textbf{93.0}
  & 82.3 & \textbf{88.0} & 78.6 \\
megacode-emb-7b-ft & 7B
  & 59.0 & 65.1 & 92.4 & 81.2 & 87.3 & 77.0 \\
\bottomrule
\end{tabular}%
}
\end{table}

Table~\ref{tab:original-label-ndcg} shows that MegaCode remains competitive under the original labels but is not uniformly the best-performing model. Fine-tuning decreases average original-label nDCG@10 by 0.5, 1.2, 1.3, and 1.6 points at the 0.5B, 1.5B, 3B, and 7B scales, respectively. In contrast, under the unified-judge protocol in Table~6, fine-tuning increases average MRR@10 by 2.1-2.9 points across the four scales. This divergence is consistent with the hidden-positive hypothesis, but the two protocols encode different relevance standards; we therefore report both views and scope the corresponding claims to their evaluation protocols.

\clearpage
\newpage
\section*{NeurIPS Paper Checklist}

\begin{enumerate}

\item {\bf Claims}
    \item[] Question: Do the main claims made in the abstract and introduction accurately reflect the paper's contributions and scope?
    \item[] Answer: \answerYes{} 
    \item[] Justification: The abstract and introduction state four contributions: (i) the unified LLM-judged evaluation protocol; (ii) the 192.9M-pair MegaCode dataset and the 680k hard-negative fine-tuning set; (iii) a family of embedding models at four scales (0.5B-7B); and (iv) scoped empirical gains, including a higher average MRR@10 for the fine-tuned 0.5B model than for the evaluated prior open models with up to 8B parameters. These claims are supported by Sections~2-4, Table~6, and Appendices~A, B, and D-F. The audit in Section~2 covers 11,861 pairs and includes manual review of 1,543 candidate hidden positives.
    

\item {\bf Limitations}
    \item[] Question: Does the paper discuss the limitations of the work performed by the authors?
    \item[] Answer: \answerYes{} 
    \item[] Justification: A dedicated Limitations section follows the Conclusion. It distinguishes the fixed-judge protocol from human ground truth, limits the scope of the GPT-5.4 audit and author manual review, and acknowledges prompt sensitivity, rank-10 truncation, and model-specific evaluation pools. It also points to the original-label evaluation in Appendix~F.    

\item {\bf Theory assumptions and proofs}
    \item[] Question: For each theoretical result, does the paper provide the full set of assumptions and a complete (and correct) proof?
    \item[] Answer: \answerNA{} 
    \item[] Justification: The paper does not include theoretical results requiring proof. The contrastive losses (Eq. 1, fine-tuning objective in Section 3) are standard CLIP-style formulations cited to prior work.

    \item {\bf Experimental result reproducibility}
    \item[] Question: Does the paper fully disclose all the information needed to reproduce the main experimental results of the paper to the extent that it affects the main claims and/or conclusions of the paper (regardless of whether the code and data are provided or not)?
    \item[] Answer: \answerYes{} 
    \item[] Justification: Section~3 specifies the data construction pipeline (heuristic pairing via Tree-sitter, reranker training on 100k LLM-labeled pairs, score-based semantic filtering, and hard-negative thresholds), backbone choices, pre-training and fine-tuning losses, and the 5,000-step training schedule with global batch sizes of 8,192 and 1,024. Section~4 and Appendix~C describe the evaluation protocol and benchmark statistics, and Appendix~A provides the judge prompt. The training and evaluation code is publicly available at \url{https://github.com/GigaCode-AI/MegaCode-Embeddings}.


\item {\bf Open access to data and code}
    \item[] Question: Does the paper provide open access to the data and code, with sufficient instructions to faithfully reproduce the main experimental results, as described in supplemental material?
    \item[] Answer: \answerYes{} 
    \item[] Justification: The training and evaluation code is publicly available at
\url{https://github.com/GigaCode-AI/MegaCode-Embeddings}. The MegaCode
corpus and model checkpoints are publicly available at
\url{https://huggingface.co/collections/GigaCode/megacode}. The released
audit artifacts include the 11{,}861-pair sample and the complete
1{,}543-pair manually reviewed subset with model judgments and manual
verdicts.

\item {\bf Experimental setting/details}
    \item[] Question: Does the paper specify all the training and test details (e.g., data splits, hyperparameters, how they were chosen, type of optimizer) necessary to understand the results?
    \item[] Answer: \answerYes{} 
    \item[] Justification: Section 3 (Training Details) lists optimizer schedule, learning rate, weight decay, gradient clipping, bfloat16 mixed precision, batch sizes for pretraining and for fine-tuning, GradCache and ZeRO-2 use, and hardware (8×H100). Evaluation details (top-10 retrieval, judge prompt, MRR@10) are in Section 4 and Appendix A.

\item {\bf Experiment statistical significance}
    \item[] Question: Does the paper report error bars suitably and correctly defined or other appropriate information about the statistical significance of the experiments?
    \item[] Answer: \answerNo{} 
    \item[] Justification: For our trained models and ablations in Tables 6, 12, 13, and 14, we report a single training run per configuration; we do not report variance across random seeds. The consistency of trends across the evaluated benchmarks and across four model scales in the main evaluation (0.5B-7B), together with the broadly consistent ordering between MRR@10 and nDCG@10 under the unified protocol, serves as the primary robustness signal.
    

\item {\bf Experiments compute resources}
    \item[] Question: For each experiment, does the paper provide sufficient information on the computer resources (type of compute workers, memory, time of execution) needed to reproduce the experiments?
    \item[] Answer: \answerYes{} 
    \item[] Justification: Section 3 reports that all experiments use a single node with 8 NVIDIA H100 GPUs, with ZeRO-2 and GradCache enabling 7B-scale training and large effective batch sizes. The total training schedule (5,000 steps for both pretraining and fine-tuning) is specified for each scale.
    
\item {\bf Code of ethics}
    \item[] Question: Does the research conducted in the paper conform, in every respect, with the NeurIPS Code of Ethics \url{https://neurips.cc/public/EthicsGuidelines}?
    \item[] Answer: \answerYes{} 
    \item[] Justification: The research conforms to the NeurIPS Code of Ethics. Training data is restricted to OSI-approved permissive licenses (MIT, Apache-2.0) within Stack v2; no human subjects or crowdsourcing are involved; LLM judges are applied uniformly across all evaluated models to avoid bias toward MegaCode.

\item {\bf Broader impacts}
    \item[] Question: Does the paper discuss both potential positive societal impacts and negative societal impacts of the work performed?
    \item[] Answer: \answerYes{} 
    \item[] Justification: Improved code retrieval supports developer productivity through faster code search, repository navigation, and retrieval-augmented code generation. Potential negative impacts are limited but include the possibility that improved retrieval over public code could surface vulnerable or insecure code patterns to users, mitigation is supported by the open release of the model, which allows downstream auditing and filtering. The work does not introduce new generative capabilities beyond what existing code LLMs already provide.
    
\item {\bf Safeguards}
    \item[] Question: Does the paper describe safeguards that have been put in place for responsible release of data or models that have a high risk for misuse (e.g., pre-trained language models, image generators, or scraped datasets)?
    \item[] Answer: \answerNA{} 
    \item[] Justification: The released  models are dual-encoder embedding models for retrieval over public code; they do not generate text or code and pose no meaningful misuse risk beyond that already present in the underlying Stack v2 corpus. Training data is sourced exclusively from MIT/Apache-2.0-licensed repositories, which were already publicly accessible.
    

\item {\bf Licenses for existing assets}
    \item[] Question: Are the creators or original owners of assets (e.g., code, data, models), used in the paper, properly credited and are the license and terms of use explicitly mentioned and properly respected?
    \item[] Answer: \answerYes{} 
    \item[] Justification: All third-party assets are credited and used within their licenses. Training data comes from the smol-ids subset of Stack v2, filtered to MIT/Apache-2.0 repositories. Backbone models (Qwen2.5-Coder, Qwen3) and tooling (Tree-sitter, DeepSpeed/ZeRO, GradCache) are cited with version information. Evaluation benchmarks (CoSQA, CoSQA+, CSN-Orig, CSN-Adv, CSN-Query, and RepoQA) are used per their original licenses and cited in Section~2 and Appendix~C.
    

\item {\bf New assets}
    \item[] Question: Are new assets introduced in the paper well documented and is the documentation provided alongside the assets?
    \item[] Answer: \answerYes{} 
    \item[] Justification: We introduce the MegaCode dataset (192.9M positive (text, code) pairs across 14 languages), the 680k hard-negative fine-tuning set, and a family of embedding models at four scales (0.5B, 1.5B, 3B, and 7B), with pre-trained and fine-tuned checkpoints at each scale. Dataset schema is documented in Appendix~B.1 (Figure~3). Per-language statistics are given in Table~\ref{tab:pairs_stats}. The dataset and model checkpoints are publicly available at the links provided in the paper.
    

\item {\bf Crowdsourcing and research with human subjects}
    \item[] Question: For crowdsourcing experiments and research with human subjects, does the paper include the full text of instructions given to participants and screenshots, if applicable, as well as details about compensation (if any)? 
    \item[] Answer: \answerNA{} 
    \item[] Justification: The paper does not involve crowdsourcing or research with external human participants. Reranker supervision and unified-judge evaluation use LLM-generated annotations from Qwen3-32B and Claude-Opus-4.6, respectively. Qwen3-32B and GPT-5.4 are additionally used for the label audit. The original-label evaluation uses existing benchmark annotations, including human-annotated 0-3 relevance grades for CSN-Query. The manual inspection reported in Section~2 was performed by the authors; no crowdworkers were recruited.
    

\item {\bf Institutional review board (IRB) approvals or equivalent for research with human subjects}
    \item[] Question: Does the paper describe potential risks incurred by study participants, whether such risks were disclosed to the subjects, and whether Institutional Review Board (IRB) approvals (or an equivalent approval/review based on the requirements of your country or institution) were obtained?
    \item[] Answer: \answerNA{} 
    \item[] Justification: The paper does not involve research with human subjects.

\item {\bf Declaration of LLM usage}
    \item[] Question: Does the paper describe the usage of LLMs if it is an important, original, or non-standard component of the core methods in this research? Note that if the LLM is used only for writing, editing, or formatting purposes and does \emph{not} impact the core methodology, scientific rigor, or originality of the research, declaration is not required.
    \item[] Answer: \answerYes{} 
    \item[] Justification: LLMs are core, declared components of the methodology rather than writing aids. Qwen3-32B is used to label 100k (comment, function) pairs for reranker training (Section 3.A). 
    Qwen3-32B and GPT-5.4 are used for the label audit reported in Section~2. Claude-Opus-4.6 is used as the unified relevance judge for evaluation across all six benchmarks. The judge prompt is provided in Appendix~A.

\end{enumerate}

\end{document}